\documentclass[letterpaper,10pt,conference]{ieeeconf}
\IEEEoverridecommandlockouts
\usepackage{amsmath,amsfonts}
\usepackage{array}
\usepackage[caption=false,font=footnotesize]{subfig}
\usepackage{textcomp}
\usepackage{stfloats}
\usepackage{url}
\usepackage{verbatim}
\usepackage{graphicx}
\usepackage{cite}
\usepackage{pifont}
\usepackage{multirow}
\usepackage{booktabs}
\usepackage{xcolor}
\usepackage[normalem]{ulem}
\usepackage{etoolbox}

\makeatletter
\renewcommand{\@IEEEtablecaptionsepspace}{\vskip 2pt\relax}
\renewcommand{\@IEEEauthorblockconfadjspace}{-1.5em}
\patchcmd{\@maketitle}{\vskip0.25in}{\vskip4.35mm}{}{\PackageError{maniprel}{Title spacing adjustment failed}{}}
\makeatother

\begin{document}

\title{\LARGE \bf
ManipRelaD: A Contact-Force-Informed Benchmark for Manipulation Relationship Detection in Cluttered Tabletop Scenes
}

\author{Yucen Peng,
        Xibo Ke,
        Guanpeng Long,
        and Weibang Bai$^{\ast}$
\thanks{
This work was supported by the Key Laboratory of Intelligent Perception and Human-Machine Collaboration (ShanghaiTech University), Ministry of Education.
Corresponding author: Weibang Bai \textit{(wbbai@shanghaitech.edu.cn)}.}
\thanks{Yucen Peng, Xibo Ke, Guanpeng Long, and Weibang Bai are with the School of Information Science and Technology, ShanghaiTech University, China.
}}

\IEEEaftertitletext{\vspace{-2mm}}
\maketitle
\thispagestyle{empty}
\pagestyle{empty}

\begin{abstract}
Safe object retrieval from dense tabletop clutter requires robots to reason not only about feasible grasps, but also about how removing one object may affect the stability of surrounding objects. Existing manipulation datasets mainly focus on object detection or grasp pose estimation, while providing limited supervision for physics-grounded manipulation relationships in cluttered scenes.
Thus, we introduce ManipRelaD, a contact-force-informed benchmark comprising a dataset, a baseline method, and an evaluation protocol for manipulation relationship detection in cluttered tabletop environments. 
The constructed dataset contains 3,036 cluttered tabletop scenes, each with multi-view RGB-D observations, instance segmentation masks, 6D object poses, and a manipulation relationship graph (MRG) derived from inter-object contact force information in the simulator.
The proposed geometry-aware MRG detection baseline method contains two stages. Stage-1 performs RGB-D object detection using DFormerV2-S and Deformable DETR, while Stage-2 uses the predicted bounding boxes to crop object point clouds, encodes them with PointNet++, and detects MRG edges by aggregating multi-level relation features from a geometry-aware Transformer.
Based on the adopted evaluation protocol, the proposed baseline method achieves a detection mAP@0.5 of 90.00\% and an F1 score of 26.37\%, outperforming all other evaluated methods on these two metrics.
\end{abstract}

\section{Introduction}
\begin{figure}[!t]
    \centering
    \includegraphics[width=0.88\linewidth]{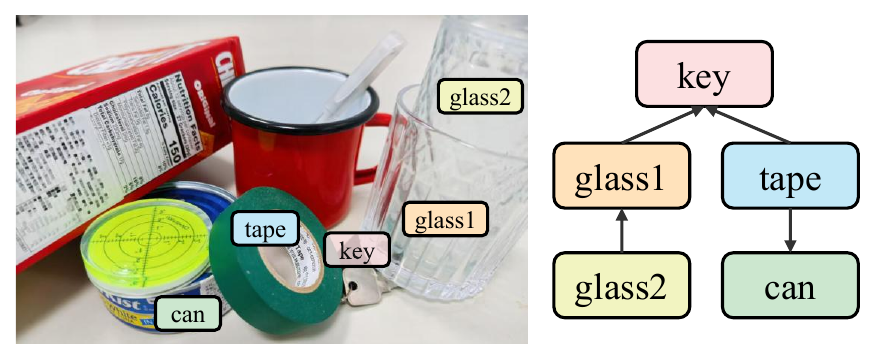}
    \vspace{-3mm}
    \caption{An example cluttered scene (left) and its corresponding MRG for retrieving the key (right).}
    \label{fig:intro_example}
    \vspace{-6mm}
\end{figure}

Retrieving target objects from cluttered scenes is a fundamental capability for robots operating in unstructured environments\cite{liu2026gazesplat}. Objects may rest on, lean against, or constrain one another, such that removing one object can destabilize its surroundings. Successful retrieval therefore requires robots to infer manipulation relationships that specify safe removal precedence, beyond merely estimating object locations and grasps~\cite{VMRN,9981077,Zuo2021GraphBasedVM,ni2019new}. Consider a cluttered tabletop scene in which a target object is partially occluded or physically constrained by surrounding objects. As illustrated in Fig.~\ref{fig:intro_example}, a manipulation relationship graph (MRG) represents objects as nodes and removal precedence as directed edges. 
Such a representation helps a robot select removal candidates, reducing the risk of cascading motion, toppling, or damage during mobile manipulation or loco-manipulation\cite{liu2026gazesplat,song2026moma}.

Existing grasping datasets provide rich supervision for object detection, pose estimation, and grasping, but do not annotate manipulation relationships~\cite{graspnet,GraspClutter6D}. Among the datasets that do model such relationships, some provide only RGB observations and relatively sparse scenes, while others encode visual occlusion rather than physics-grounded support dependencies~\cite{VMRN,MetaGraspNetV2}. Moreover, removal-based annotation incurs simulation overhead~\cite{REGRAD} and may miss load-bearing interactions under redundant support. Pairwise contact forces can reveal these interactions without repeated removal trials. Several representative manipulation relationship detection methods rely primarily on RGB appearance and 2D spatial cues~\cite{VMRN,9981077,rabino2025modern}. Depth provides complementary 3D geometric cues that help characterize object configurations and infer manipulation relationships in cluttered scenes.

To address these limitations, we introduce ManipRelaD, a contact-force-informed benchmark for manipulation relationship detection in dense tabletop clutter. Its dataset is generated in NVIDIA Isaac Sim~\cite{NVIDIA_Isaac_Sim} and provides multi-view RGB-D images, instance segmentation, 6D object poses, and MRGs. The multiple views include top-down, oblique, and side perspectives. The MRGs are derived from inter-object contact forces recorded after each scene has settled in Isaac Sim.
To exploit 3D geometry, we develop a geometry-aware MRG detection baseline method. Stage-1 uses DFormerV2-S and Deformable DETR to detect objects from RGB-D inputs. Concurrently, the aligned depth map is back-projected into a 3D scene point cloud. Stage-2 uses bounding boxes to crop object point clouds from the scene point cloud, encodes them with PointNet++, and integrates the resulting features with semantic, positional, and pairwise geometric cues. 
A relationship prediction head aggregates the multi-level relation features produced by a geometry-aware Transformer to detect MRG edges.

Our main contributions are as follows:

\textbf{(1) Multi-view ManipRelaD dataset.}
We provide the ManipRelaD dataset for manipulation relationship detection in dense tabletop clutter. It contains 3,036 scenes with 1 to 30 objects, each captured from 10 views, and provides instance segmentation, 6D object poses, and MRGs.

\textbf{(2) Contact-force-based MRG annotation procedure.}
We develop an automated contact-force-based MRG annotation procedure for the ManipRelaD dataset, which identifies directed manipulation relationships from normalized inter-object contact-force contributions in settled scenes in the simulator. 

\textbf{(3) Geometry-aware MRG detection baseline method.}
The benchmark includes a ManipRelaD baseline method combining RGB-D object detection with object-level point-cloud encoding. The method integrates geometric, semantic, positional, and pairwise geometric cues through a geometry-aware Transformer for MRG detection.

\section{Related Work}
\subsection{Object Detection, Segmentation, and Pose Estimation}

Progress in computer vision has yielded diverse object detection and segmentation datasets for cluttered environments. Broad-coverage datasets such as MS-COCO~\cite{lin2014microsoft} provide large-scale instance segmentation annotations across common object categories. ILSO~\cite{li2021instance} and SOC~\cite{fan2022salient} instead target visibility challenges by emphasizing heavily occluded objects in complex scenes.

Industrial bin-picking has motivated benchmarks, synthetic pipelines, and multimodal datasets for clutter. CEPB~\cite{CEPB} evaluates warehouse manipulation systems, whereas Ummadisingu et al.~\cite{9812448} generate synthetic images of filled food trays to train instance segmentation models for grasping food items in clutter. OCID-Ref~\cite{wang-etal-2021-ocid} complements these settings with RGB and point-cloud observations of cluttered tabletop and floor scenes.

Object pose estimation datasets include T-LESS~\cite{tless} for texture-less rigid objects, YCB-Video~\cite{xiang2018posecnn} for real-world household-object sequences, and PACE~\cite{PACE} for real and synthetic objects in cluttered scenes, or even with event vision for dynamic objects\cite{wang2026keypoint}. Although these datasets provide rich perception annotations, they do not capture how object interactions constrain stable object removal.

\subsection{Manipulation Relationship Datasets}
Several datasets support manipulation relationship detection in cluttered scenes. VMRD~\cite{VMRN} provides real-world images annotated with object categories, locations, and pairwise manipulation relationships, but contains only RGB observations and three to four objects per scene on average. REGRAD~\cite{REGRAD} provides large-scale relational grasping data from simulated SAPIEN tabletop scenes~\cite{Xiang_2020_SAPIEN}, including 2D and 3D observations, object poses, grasps, and motion-inferred relationships. Its per-object removal-and-restoration procedure costs more as scene complexity grows, and scene restoration may introduce pose deviations or inconsistent contact states. Motion-based inference may also include indirect dependencies propagated through support chains.

Other datasets provide graph- or order-based supervision closely related to MRGs, but their annotations differ from explicit pairwise manipulation relationships. MetaGraspNetV2~\cite{MetaGraspNetV2} provides amodal segmentation, 6D poses, grasp labels, and object-layout graphs for real and synthetic bin-picking scenes, but its graphs encode visual occlusion pairs within a container.
Yan et al.~\cite{yan2026learning} provide global removal-order supervision for top-down tabletop scenes with up to 60 objects rather than pairwise MRG annotations. In contrast, the ManipRelaD dataset provides multi-view RGB-D observations with contact-force-based pairwise MRG annotations.

\subsection{Manipulation Relationship Detection Methods}
VMRN~\cite{VMRN}, an early vision-based method, combines CNN-based object detection with an object-pairing pooling layer (OP2L) for pairwise relationship detection. Later methods incorporate broader scene context when detecting pairwise manipulation relationships. Ding et al.~\cite{9981077} use a gated graph neural network with positional encoding to propagate contextual information among objects and reduce redundant or missing relationship detections. GSAGED~\cite{GSAGED} introduces hierarchical graph sampling to balance local object interactions and global context. Other methods incorporate fully connected conditional random fields (CRFs) optimized through recurrent neural networks (RNNs) to penalize incompatible relationship configurations and suppress inconsistent detections~\cite{ding2025relationship}. Recursive support broadcasting uses particle-based local dynamics to iteratively update MRGs under severe occlusion during target retrieval~\cite{li2024broadcasting}.

Transformer-based architectures have also been used for relationship detection. D3G~\cite{rabino2025modern} jointly detects objects and predicts a dependency-graph adjacency matrix using an end-to-end Transformer. Overall, most existing methods rely primarily on RGB and 2D spatial cues, whereas the ManipRelaD baseline incorporates object point clouds and pairwise geometric features.

\section{Contact-Force-Informed Dataset Generation}
\subsection{Manipulation Relationship Modeling}
\label{sec:relationship_modeling}

\begin{figure}[t]
\centering
\includegraphics[width=0.88\linewidth]{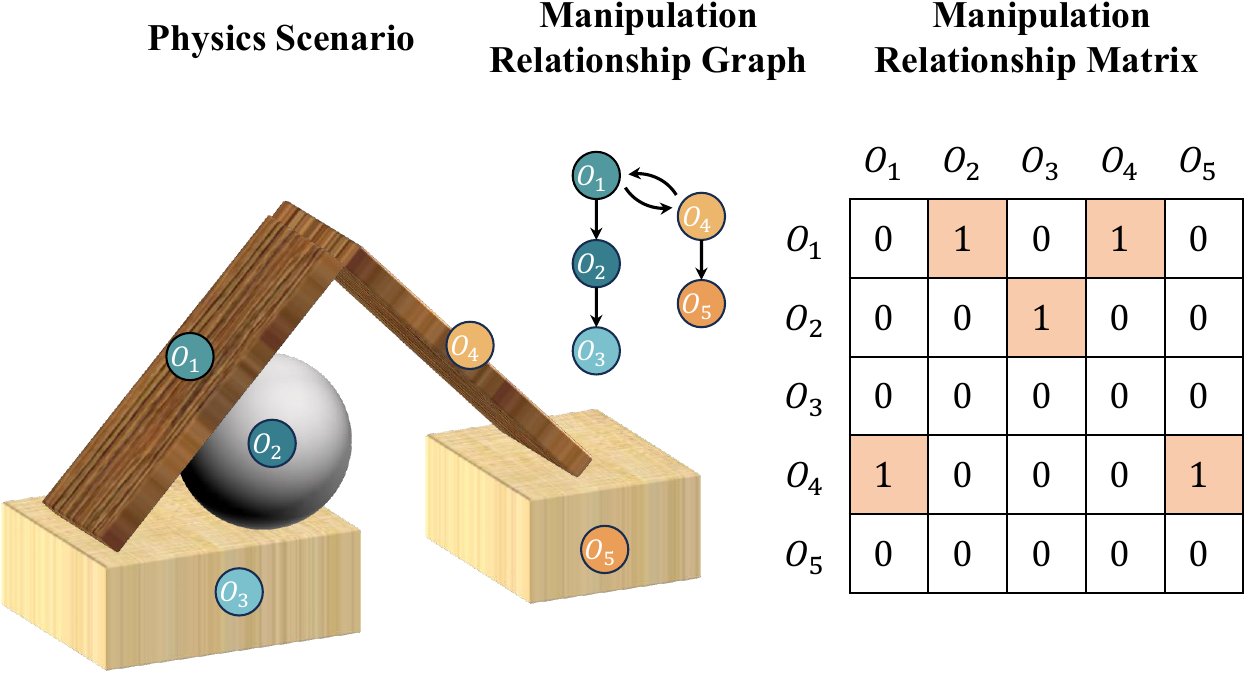}
\vspace{-2mm}
\caption{Illustration of an MRG. Left: a cluttered physical scene with complex spatial arrangements, including tilted objects and mutually supporting structures. Middle: the corresponding graph, where nodes represent object instances and directed edges represent manipulation relationships. Right: the manipulation relationship matrix used to encode the graph.}
\label{fig:defmrg}
\vspace{-6mm}
\end{figure}

We represent each scene as an MRG $G = (V, E)$ over $N$ object instances, as shown in Fig.~\ref{fig:defmrg}. Each node $v \in V$ denotes an object instance, and $E$ denotes the set of directed edges. For two distinct object indices $i,j \in \{1,\ldots,N\}$, a directed edge $i \to j$ encodes that object $i$ should be removed before object $j$.
The graph is encoded as a manipulation relationship matrix $A \in \{0,1\}^{N \times N}$, where $A_{ij} = 1$ denotes the directed edge $i \to j$.

\subsection{Object Asset Selection}
The object assets are sourced from OmniObject3D~\cite{omniobject3d}, which provides textured 3D scans of everyday objects. A total of 142 object assets spanning 140 semantic categories are selected. They span six semantic domains: food (48.6\%), household items (16.9\%), personal care objects (11.3\%), toys (8.5\%), office items (7.7\%), and tools (7.0\%).

\subsection{Scene Generation}
All scenes are generated using NVIDIA Isaac Sim~\cite{NVIDIA_Isaac_Sim}, which provides a physics-based simulation environment for large-scale clutter generation. Initial object poses are generated by arranging the sampled objects into vertical layers above the workspace with a fixed inter-layer offset. Within each layer, objects are positioned inside a bounded horizontal region while satisfying a minimum spacing constraint to avoid initial overlap. Small perturbations are applied to the initial object poses and linear velocities. After initialization, all objects are released under gravity and allowed to settle on the table, forming stable cluttered arrangements.
Tabletop and wall appearances are randomized using scanned PBR materials from ambientCG~\cite{ambientcg} to increase visual diversity.

Each scene is captured from multiple camera views. Camera poses are sampled from a bounded spherical band around the workspace, and each camera is oriented toward the center of the object placement region above the table. To maintain sufficient viewpoint diversity, a minimum angular separation is enforced between every pair of cameras. A small roll perturbation is also applied to each camera to introduce natural variation in viewpoints.

\subsection{Contact-Force Acquisition}
\label{sec:physical_information}
High-level contact-sensing interfaces often provide only body-level aggregate contact forces without identifying the contacting counterparts or the spatial distribution of individual contacts. To obtain pairwise physical measurements for relationship annotation, we extend the Isaac Lab~\cite{isaaclab} contact sensor using the low-level NVIDIA PhysX contact-reporting interface provided by Isaac Sim~\cite{NVIDIA_Isaac_Sim}. Direct access to the underlying contact buffers provides contact-point positions, normal-force vectors, and friction-force samples. Separate contact-filter entries are assigned to each object and the table, allowing object--object interactions to be distinguished from object--table support without suppressing either collision type. At each physics step, the normal-force vectors over all contact points are summed for each object pair.

\subsection{Contact-Force-Based MRG Annotation Procedure}
\label{sec:force_inference}
After each scene settles, we derive its MRG from inter--object contact forces without removing objects.
Let $\mathbf{F}_{ij}^{(t)}$ denote the aggregated normal contact force exerted by candidate supporter $i$ on object $j$ at time step $t$, and let $\mathbf{n}_{\mathrm{up}}=-\mathbf{g}/\|\mathbf{g}\|_2$ denote the upward direction, where $\mathbf{g}$ is the gravitational-acceleration vector.
At each simulation step, the contact sensor aggregates all contacts between each object pair. Table contacts, self-contacts, and contacts involving inactive objects are excluded. Let \(\mathbb{I}\{\cdot\}\) denote the indicator function, which equals \(1\) if the enclosed condition holds and \(0\) otherwise. To reduce step-to-step fluctuations in the contact-force measurements caused by numerical jitter in the physics engine, the filtered force contributions are averaged over $T$ consecutive simulation steps. Specifically, only forces with nonnegative upward components are retained to compute:

\begin{equation}
    u_{ij} = \frac{1}{T}\sum_{t=1}^{T}
\mathbb{I}\!\left(\mathbf{F}_{ij}^{(t)}\!\cdot\!\mathbf{n}_{\mathrm{up}}\geq 0\right)
\left(\mathbf{F}_{ij}^{(t)}\!\cdot\!\mathbf{n}_{\mathrm{up}}\right), 
\end{equation}

\begin{equation}
    m_{ij} = \frac{1}{T}\sum_{t=1}^{T}
\mathbb{I}\!\left(\mathbf{F}_{ij}^{(t)}\!\cdot\!\mathbf{n}_{\mathrm{up}}\geq 0\right)
\left\|\mathbf{F}_{ij}^{(t)}\right\|_2 .
\end{equation}

Here, $u_{ij}$ and $m_{ij}$ denote the time-averaged upward and magnitude contributions. These contributions are normalized over all active candidate supporters of object $j$:
\begin{equation}
r_{ij}^{\mathrm{up}}=\frac{u_{ij}}{\sum_{k\neq j}u_{kj}},
\qquad
r_{ij}^{\mathrm{mag}}=\frac{m_{ij}}{\sum_{k\neq j}m_{kj}}.
\end{equation}
Each ratio is set to zero when its denominator does not exceed $\epsilon_{\mathrm{norm}}=10^{-8}$.

\begin{figure}[t]
\centering
\includegraphics[width=0.88\linewidth]{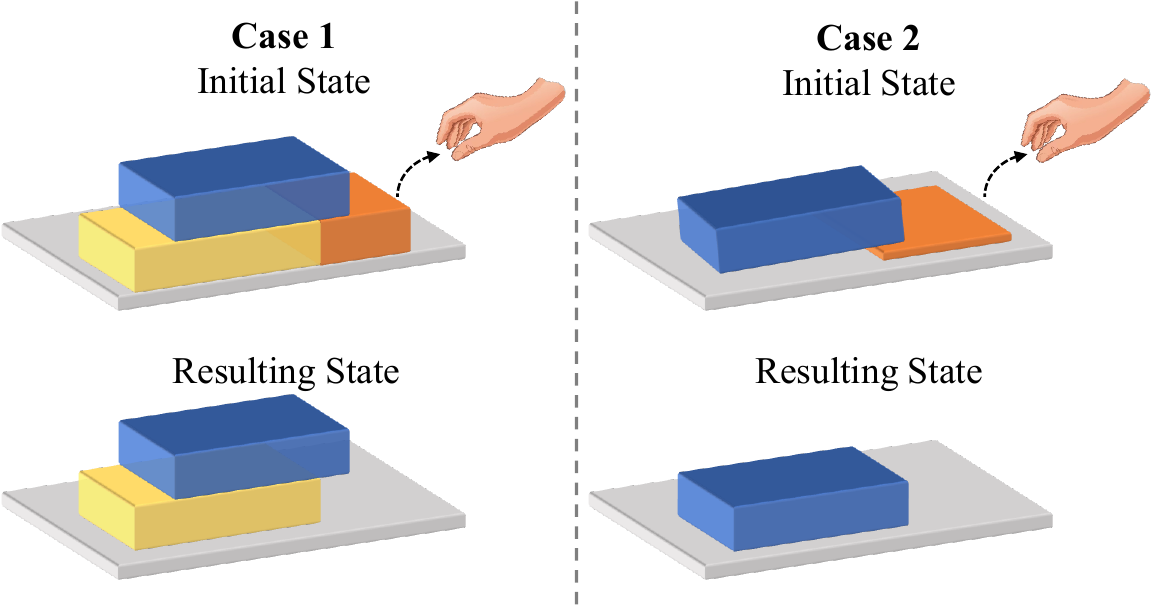}
\vspace{-2mm}
\caption{
MRG detection examples involving load-bearing interactions under redundant support.
In both cases, the orange block bears part of the load of the blue block. Removing the orange block does not cause noticeable displacement or rotation of the blue block in Case 1, and the same may hold in Case 2 when the orange block has a sufficiently small height.
}
\label{fig:minisupport}
\vspace{-9mm}
\end{figure}

An edge $j\rightarrow i$ is added if either the normalized upward contribution $r_{ij}^{\mathrm{up}}$ or the normalized magnitude contribution $r_{ij}^{\mathrm{mag}}$ meets or exceeds the threshold $\tau$:
\begin{equation}
    A_{ji}
    =
    \mathbb{I}
    \left(
        r_{ij}^{\mathrm{up}}\ge\tau
        \;\lor\;
        r_{ij}^{\mathrm{mag}}\ge\tau
    \right),
    \qquad
    \tau=0.1.
\end{equation}
The upward contribution measures vertical support, whereas the magnitude contribution additionally accounts for the lateral components of qualifying contact forces.
Meanwhile, the contact-force-based criterion can preserve manipulation relationships arising from direct load-bearing interactions that removal-based annotation may fail to capture under redundant support, as illustrated in Fig.~\ref{fig:minisupport}.

\section{Baseline Method}

\subsection{RGB-D Object Detection}
\begin{figure*}[t]
\centering
\includegraphics[width=\textwidth]{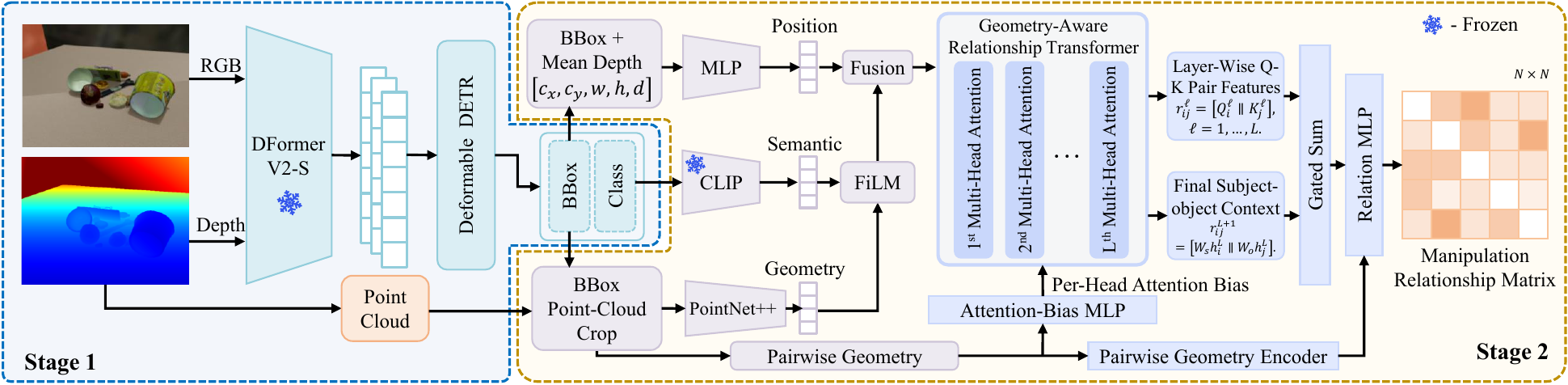}
\vspace{-5mm}
\caption{Overview of the geometry-aware MRG detection baseline. Stage-1 uses DFormerV2-S and Deformable DETR to predict object bounding boxes and classes from RGB-D inputs, while back-projecting depth into a 3D scene point cloud. The predicted bounding boxes are used to crop object point clouds for Stage-2. PointNet++ extracts geometric features from these object point clouds, and the resulting features are combined with semantic and positional features as input to a geometry-aware relationship Transformer. Pairwise geometry provides per-head attention biases and is separately encoded for relationship detection. Gated Sum aggregates layer-wise query--key pair features and final subject--object context. The resulting gated representation is concatenated with the encoded pairwise geometry feature and passed to a relation MLP to produce the manipulation relationship matrix.}
\label{fig:method_overview}
\vspace{-4mm}
\end{figure*}

Fig.~\ref{fig:method_overview} illustrates the overall architecture of the geometry-aware MRG detection baseline. In Stage-1, the RGB-D object detector takes an RGB image and its aligned depth map as input and identifies the object instances required by the subsequent MRG detection stage. DFormerV2-S~\cite{yin2025dformerv2} uses geometry priors derived from pairwise depth differences and 2D spatial distances to guide self-attention over visual features. Multi-scale features from its last three stages are projected and passed to Deformable DETR~\cite{zhu2021deformabledetr}.
The Deformable DETR encoder aggregates the multi-scale scene features, while learned object queries in the decoder produce object-level representations for category classification and bounding-box regression. Stage-1 outputs a set of object bounding boxes, semantic categories, and confidence scores. 

\subsection{Object Representation and Multimodal Fusion}

\subsubsection{Object Point-Cloud Cropping and Encoding}

The aligned depth map is back-projected into a 3D scene point cloud using camera parameters, with each point's image coordinates retained. For the $i$-th detected object, its predicted bounding box is used to crop the corresponding object point cloud, from which $M=512$ points are sampled to form $P_i \in \mathbb{R}^{M \times 3}$. A PointNet++ encoder~\cite{qi2017pointnetplusplus} maps $P_i$ to a 256-dimensional object-level geometric feature $f_{\mathrm{geo}}^{(i)} \in \mathbb{R}^{256}$.

\subsubsection{Semantic and Positional Encoding}

A fixed semantic prototype table contains one normalized CLIP~\cite{radford2021clip} ViT-B/32 text embedding for each of the 140 category names. The frozen table is indexed by the predicted category, and a trainable projection maps the retrieved prototype to a 32-dimensional semantic feature $f_{\mathrm{sem}}^{(i)} \in \mathbb{R}^{32}$.

A 5-dimensional position vector $v_{\mathrm{pos}}^{(i)}=[c_x,c_y,w,h,d]$ is also constructed,
where $(c_x,c_y)$ and $(w,h)$ denote the normalized center and size of the predicted bounding box, respectively, and $d$ is the mean depth of the corresponding object point cloud. A multilayer perceptron (MLP) maps this vector to a 128-dimensional position feature $f_{\mathrm{pos}}^{(i)} \in \mathbb{R}^{128}$.

\subsubsection{Semantic-Conditioned Feature Fusion}

Feature-wise linear modulation (FiLM)~\cite{perez2018film} conditions the geometric representation on object semantics:
\begin{equation}
\begin{aligned}
    \relax[\Delta\gamma_i,\beta_i]
    &= h_{\mathrm{FiLM}}\!\left(f_{\mathrm{sem}}^{(i)}\right), 
    \qquad \gamma_i = 1 + \tanh(\Delta\gamma_i), \\
    \widetilde f_{\mathrm{geo}}^{(i)}
    &= \gamma_i \odot f_{\mathrm{geo}}^{(i)} + \beta_i.
\end{aligned}
\end{equation}
Here, $h_{\mathrm{FiLM}}$ is a trainable projection; $\Delta\gamma_i$ and $\beta_i$ are the 256-dimensional residual scale offset and shift; $\gamma_i$ is the resulting modulation scale; and $\odot$ denotes element-wise multiplication.  Finally, the modulated geometric feature and the position feature are concatenated and processed by a linear layer, ReLU activation, and Layer Normalization:
\begin{equation}
    f_i = \operatorname{LayerNorm}\!\left(
        \operatorname{ReLU}\!\left(
            W_{\mathrm{obj}}
            \Big[\widetilde f_{\mathrm{geo}}^{(i)} \parallel f_{\mathrm{pos}}^{(i)}\Big]
            + b_{\mathrm{obj}}
        \right)
    \right),
\end{equation}
where $W_{\mathrm{obj}}$ and $b_{\mathrm{obj}}$ are the learnable projection matrix and bias, respectively; $\parallel$ denotes feature concatenation; and $f_i\in\mathbb{R}^{256}$ is the resulting unified representation of object $i$.

\subsection{Geometry-Aware Relationship Detection}

\subsubsection{Pairwise Geometry Feature and Contextual Encoding}

For each ordered object pair $(i,j)$, let $\mathbf{c}_i$ and $\mathbf{c}_j$ denote the centers of the 3D bounding boxes computed from their respective object point clouds. The directed displacement and its horizontal projection are defined as:
\begin{equation}
\begin{aligned}
    \Delta\mathbf{c}_{ij}
    &= \mathbf{c}_j - \mathbf{c}_i
    = [\Delta x_{ij},\Delta y_{ij},\Delta z_{ij}]^{\top}, \\
    \Delta\mathbf{c}_{ij}^{xy}
    &= [\Delta x_{ij},\Delta y_{ij}]^{\top}.
\end{aligned}
\end{equation}
The corresponding 8-dimensional geometric descriptor is:
\begin{equation}
\begin{split}
    g_{ij} = [&\Delta x_{ij},\Delta y_{ij},\Delta z_{ij},
    \log(1+\|\Delta\mathbf{c}_{ij}^{xy}\|_2),
    \\
    &\operatorname{IoU}_{\mathrm{BEV}}, o_z,
    \log\frac{V_j+\epsilon_{\mathrm{vol}}}{V_i+\epsilon_{\mathrm{vol}}},
    \operatorname{IoU}_{\mathrm{3D}}],
\end{split}
\end{equation}
where $o_z$ is the ratio of the nonnegative overlap length of the two boxes along the $z$-axis to their total vertical span, given by $\max(z_i^{\max},z_j^{\max})-\min(z_i^{\min},z_j^{\min})+\epsilon_{\mathrm{vol}}$. $V_i$ and $V_j$ are the volumes of the corresponding 3D bounding boxes. A value of $\epsilon_{\mathrm{vol}}=10^{-6}$ is used for numerical stability. Bird's-eye view (BEV) IoU and 3D IoU are computed from these boxes.

The descriptor $g_{ij}$ serves two complementary roles. First, an attention-bias MLP maps $g_{ij}$ to an $H$-dimensional vector of head-specific geometry biases, where $H=8$ is the number of attention heads. The object representations ${f_1,\ldots,f_N}$ are processed by a three-layer Transformer encoder~\cite{vaswani2017attention} with a hidden dimension of 256. In each Transformer layer, the biases are added to the corresponding scaled dot-product attention logits before the softmax operation, allowing self-attention to account explicitly for the directed spatial configuration of each ordered object pair.
Second, $g_{ij}$ is independently mapped by a learnable encoder $\phi_{\mathrm{pair}}$ to the pairwise geometry feature $f_{\mathrm{pair}}^{(i,j)}=\phi_{\mathrm{pair}}(g_{ij})$ for final relationship detection.

\subsubsection{Multi-Level Relation Feature Aggregation}

Following the gated relation aggregation strategy of EGTR~\cite{im2024egtr}, the relation head constructs two complementary feature types for each ordered object pair $(i,j)$: $L$ layer-wise Q--K pair features and one final subject--object context feature:
\begin{equation}
r_{ij}^{(\ell)}=
\begin{cases}
[Q_i^{(\ell)} \parallel K_j^{(\ell)}], & \ell=1,\ldots,L,\\
[W_s h_i^{(L)} \parallel W_o h_j^{(L)}], & \ell=L+1,
\end{cases}
\end{equation}
where $Q_i^{(\ell)},K_j^{(\ell)}\in\mathbb{R}^{D}$ are the projected query and key features, $h_i^{(L)}$ and $h_j^{(L)}$ are the final contextualized object features, and $W_s$ and $W_o$ are learned subject and object projections. With $D=256$ and $L=3$, all $r_{ij}^{(\ell)}\in\mathbb{R}^{2D}$.

A shared linear projection predicts feature-conditioned gate logits and aggregates the $L+1$ relationship features:
\begin{align}
a_{\ell,ij}
&=
\mathbf{w}_g^{\top}r_{ij}^{(\ell)}+b_g, \\
r_{ij}^{\mathrm{gate}}
&=
\sum_{\ell=1}^{L+1}
\sigma(a_{\ell,ij})r_{ij}^{(\ell)}.
\end{align}
Although $(\mathbf{w}_g,b_g)$ are shared across object pairs and feature levels, the gates remain pair- and level-specific through their dependence on $r_{ij}^{(\ell)}$, and are applied independently without cross-level normalization. The gated representation is concatenated with the pairwise geometry feature for relationship detection:
\begin{equation}
z_{ij}
=
h_{\mathrm{rel}}\!\left(
[r_{ij}^{\mathrm{gate}}
\parallel f_{\mathrm{pair}}^{(i,j)}]
\right),
\end{equation}
where $h_{\mathrm{rel}}$ is the relation MLP, $z_{ij}$ the directed relationship logit, and $p_{ij}=\sigma(z_{ij})$ its probability.

At the evaluation threshold $\eta$, the binary adjacency estimate is
$\hat{A}_{ij}=\mathbb{I}\!\left(p_{ij}\geq\eta\right)$. Self-relationships are invalid and excluded during training and evaluation.

\subsection{Relationship Detection Objective}

Positive relationships constitute only a small fraction of the valid directed object pairs. The relationship-detection network is therefore optimized using a weighted combination of Focal Tversky, Dice, and binary cross-entropy losses:
\begin{equation}
    \mathcal{L}_{\mathrm{rel}}
    = 0.3\mathcal{L}_{\mathrm{FT}}
    + 0.7\mathcal{L}_{\mathrm{Dice}}
    + 0.05\mathcal{L}_{\mathrm{BCE}}.
\end{equation}
Let $\mathcal{E}$ be the valid directed object pairs excluding padding and self-relationships. For each $e\in\mathcal{E}$, let $z_e$, $p_e=\sigma(z_e)$, and $y_e\in\{0,1\}$ denote the relationship logit, probability, and ground-truth label, respectively. The Focal Tversky term is:
\begin{equation}
\mathcal{L}_{\mathrm{FT}}=
\left(
1-\frac{\mathrm{TP}+\epsilon}
{\mathrm{TP}+\alpha\mathrm{FN}+\beta\mathrm{FP}+\epsilon}
\right)^{\gamma},
\end{equation}
where $\mathrm{TP}=\sum_{e\in\mathcal{E}}p_e y_e$, $\mathrm{FN}=\sum_{e\in\mathcal{E}}y_e(1-p_e)$, and $\mathrm{FP}=\sum_{e\in\mathcal{E}}(1-y_e)p_e$. The parameters are set to $\alpha=0.6$, $\beta=0.4$, and $\gamma=1.5$. The soft Dice term over the same set of valid object pairs is:
\begin{equation}
\mathcal{L}_{\mathrm{Dice}}
=1-
\frac{2\sum_{e\in\mathcal{E}}p_e y_e+\epsilon}
{\sum_{e\in\mathcal{E}}p_e+\sum_{e\in\mathcal{E}}y_e+\epsilon},
\end{equation}
where $\epsilon=10^{-5}$ is the shared smoothing constant used for numerical stability. The overlap-based terms reduce the effect of relationship sparsity, while the binary cross-entropy term provides direct supervision for individual directed edges. Stage-1 is trained separately using the standard Deformable DETR detection objective~\cite{zhu2021deformabledetr}, which combines sigmoid focal loss for classification with $\ell_1$ and generalized IoU losses for bounding-box regression.

\section{Experiments and Evaluation}
\subsection{Experimental Setup and Dataset Statistics}
\begin{figure}[t]
\centering
\includegraphics[width=0.95\linewidth]{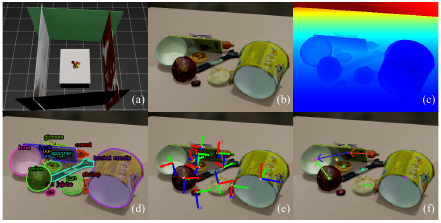}
\vspace{-3mm}
\caption{Overview of the ManipRelaD dataset. (a) to (f) show the simulation environment, RGB image, depth map, instance segmentation, 6D object poses, and MRG.}
\label{fig:dataset_overview}
\vspace{-5mm}
\end{figure}

Each simulation environment contains an open tabletop workspace observed by ten surrounding cameras, with four distant walls used solely as visual backgrounds. An example environment and its multimodal observations and annotations are shown in Fig.~\ref{fig:dataset_overview}.
The ManipRelaD dataset contains 3,036 cluttered tabletop scenes with 1 to 30 objects and 92 to 115 scenes per object count. Each scene is observed from ten viewpoints, yielding 30,360 RGB-D image pairs. All scenes provide instance segmentation, 6D object poses, and MRGs. 
Table~\ref{tab:dataset_comparison} compares the ManipRelaD dataset with related object-centric datasets in terms of annotations, scale, scene complexity, and data source.

\begin{table*}[htbp]
\centering
\small
\caption{Comparison with Related Object-Centric Datasets}
\resizebox{\textwidth}{!}{\begin{tabular}{lcccccccccc}
\toprule
\multirow{2}*[-0.8em]{\textbf{Dataset}} 
& \multicolumn{4}{c}{\textbf{Annotations}} 
& \multicolumn{3}{c}{\textbf{Scale}} 
& \multicolumn{2}{c}{\textbf{Scene Complexity}} 
& \multirow{2}*[-0.8em]{\begin{tabular}[c]{@{}c@{}}\textbf{Dataset}\\ \textbf{Type}\end{tabular}} \\

\cmidrule(lr){2-5}
\cmidrule(lr){6-8}
\cmidrule(lr){9-10}

 & Modality & Segm. & Obj. Pose & \begin{tabular}[c]{@{}c@{}}MRG\\(Labeling)\end{tabular}
 & Object Set & Scenes & Images 
 & \begin{tabular}[c]{@{}c@{}}Objects\\per Scene\end{tabular} 
 & \begin{tabular}[c]{@{}c@{}}Environment\\ Type(s)\end{tabular} &  \\
\midrule

CEPB~\cite{CEPB_dataset} 
& RGB-D & \ding{51} & \ding{51} & \ding{55} 
& 40 & 50K & 1.5M & $\leq$40 & bin & sim \\

OCID-Ref~\cite{wang-etal-2021-ocid} 
& RGB + point cloud & \ding{51} & \ding{55} & \ding{55} 
& 58 cat. & 2.3K & 2.3K & $\sim$7.7 & table, floor & real \\

YCB-Video~\cite{xiang2018posecnn} 
& RGB-D & \ding{51} & \ding{51} & \ding{55} 
& 21 & 92 & 130K & $\sim$4.5 & table & real \\

T-LESS~\cite{tless} 
& RGB-D & \ding{51} & \ding{51} & \ding{55} 
& 30
& \begin{tabular}[c]{@{}c@{}}30 train seq.\\20 test scenes\end{tabular}
& \begin{tabular}[c]{@{}c@{}}$\sim$39K train\\$\sim$10K test\\per sensor\end{tabular}
& \begin{tabular}[c]{@{}c@{}}1 (train)\\$\sim$7 (test)\end{tabular}
& \begin{tabular}[c]{@{}c@{}}isolated (train)\\table (test)\end{tabular} & real \\

PACE~\cite{PACE} 
& RGB-D & \ding{51} & \ding{51} & \ding{55} 
& \begin{tabular}[c]{@{}c@{}}238 (real)\\931 (sim.)\end{tabular}
& \begin{tabular}[c]{@{}c@{}}300 videos (real)\\-- (sim.)\end{tabular}
& \begin{tabular}[c]{@{}c@{}}55K (real)\\100K (sim.)\end{tabular}
& \begin{tabular}[c]{@{}c@{}}$\sim$4.7 (real)\\$\sim$24 (sim.)\end{tabular}
& \begin{tabular}[c]{@{}c@{}}indoor (real)\\synthetic clutter (sim.)\end{tabular} & real, sim \\

GraspNet-1B~\cite{graspnet} 
& RGB-D & \ding{51} & \ding{51} & \ding{55} 
& 88 & 190 & 97K & $\sim$8.9 & table & real \\

GraspClutter6D~\cite{GraspClutter6D} 
& RGB-D & \ding{51} & \ding{51} & \ding{55} 
& 200 & 1000 & 52K & $\sim$14.1 & bin, shelf, table & real \\

VMRD~\cite{VMRN} 
& RGB & \ding{55} & \ding{55} & \begin{tabular}[c]{@{}c@{}}\ding{51}\\(Manual)\end{tabular}
& $\sim$200 & -- & 5.2K & $\sim$3.4 & table & real \\

REGRAD~\cite{REGRAD} 
& RGB-D & \ding{51} & \ding{51} & \begin{tabular}[c]{@{}c@{}}\ding{51}\\(Automatic,removal)\end{tabular}
& 50K & 111.8K & 900K & 1--20 & table & sim \\

MetaGraspNetV2~\cite{MetaGraspNetV2} 
& RGB-D & \ding{51} & \ding{51} & \begin{tabular}[c]{@{}c@{}}$\triangle$\textsuperscript{a}\\(Rule-based)\end{tabular}
& 82
& \begin{tabular}[c]{@{}c@{}}8K (sim.)\\800 (real)\end{tabular}
& \begin{tabular}[c]{@{}c@{}}296K (sim.)\\3.2K (real)\end{tabular}
& \begin{tabular}[c]{@{}c@{}}10 (sim.)\\15 (real)\end{tabular} & bin & sim, real \\

Yan et al.~\cite{yan2026learning} 
& RGB-D & \ding{55} & \ding{55} & \begin{tabular}[c]{@{}c@{}}$\triangle$\textsuperscript{b}\\(VLM-generated)\end{tabular}
& \begin{tabular}[c]{@{}c@{}}5 cat. (sim.)\\2 cat. (real)\end{tabular}
& --
& \begin{tabular}[c]{@{}c@{}}163K (sim.)\\33K (real)\end{tabular}
& \begin{tabular}[c]{@{}c@{}}24, 36, 60 (sim.)\\-- (real)\end{tabular} & table & sim, real \\

\bf{ManipRelaD dataset}
& RGB-D & \ding{51} & \ding{51} &
\begin{tabular}[c]{@{}c@{}}
\ding{51}\\
(Automatic, \bf{contact-force})
\end{tabular}
& 142 & 3.0K & 30.4K & 1--30 & table & sim \\[1.5ex]
\bottomrule
\end{tabular}
}

\par
\vspace{1mm}
\noindent
\parbox{\textwidth}{\footnotesize 
\ding{51}, $\triangle$, and \ding{55} indicate explicit pairwise MRG annotations, related but non-equivalent supervision, and no MRG-related supervision, respectively. 
\textsuperscript{a}\, MetaGraspNetV2 uses rule-based, occlusion-derived object-layout graphs.
\textsuperscript{b}\, Yan et al. use a VLM with spatial priors for global removal-order supervision.
}
\label{tab:dataset_comparison}
\vspace{-5mm}
\end{table*}

\subsection{Benchmark Setup and Baseline Evaluation}
The ManipRelaD benchmark uses the scene-level data partitions and evaluation protocol described below. The following experiments compare the ManipRelaD baseline method with the evaluated methods under the same protocol.

\subsubsection{Implementation Details}
The ManipRelaD dataset is partitioned by scene into approximately 80\%, 10\%, and 10\% training, validation, and test partitions. All ten views of each scene are assigned to the same partition to prevent cross-view leakage. The ManipRelaD baseline is implemented in PyTorch.
Training proceeds in three phases. First, DFormerV2-S and Deformable DETR are jointly trained for Stage-1 RGB-D object detection. Second, Stage-2 is pretrained on object point clouds cropped using ground-truth bounding boxes. Finally, Stage-1 is frozen, and Stage-2 is fine-tuned on object point clouds cropped using predicted bounding boxes.
Both stages use AdamW. Stage-1 is trained for 50 epochs with a batch size of 2 and learning rates of $1\times10^{-4}$ and $1\times10^{-5}$ for Deformable DETR and DFormerV2-S, respectively. Stage-2 is pretrained for up to 100 epochs at $5\times10^{-5}$ and fine-tuned for up to 30 epochs at $2\times10^{-5}$, with a reduced learning rate of $5\times10^{-6}$ for PointNet++ during fine-tuning.

\subsubsection{Evaluation Metrics}
Scene-level MRG detection is evaluated over valid off-diagonal object pairs, excluding self-relationships.
We report detection mAP@0.5, object-pair precision (OP), object-pair recall (OR), and their harmonic mean F1.
Detection mAP@0.5 is computed by averaging all-point interpolated average precision over object classes present in the evaluated set. OP, OR, and F1 are micro-averaged over positive directed relationship triplets after object matching. Full-scene accuracy (SceneAcc) is the percentage of images for which all predicted and ground-truth objects are matched one-to-one and the complete directed relationship graph is predicted exactly. GT/Pred denotes the ground-truth and predicted positive-edge ratios, each computed as the total number of positive edges divided by the total number of off-diagonal directed pairs in the corresponding full graphs. Metrics are reported by object count.

\subsubsection{Comparison with Existing Methods}
\paragraph{Evaluation Protocol}
All evaluated methods are trained on the same training partition and evaluated on the same test subset of 3,300 images, with 110 images for each object count from 1 to 30.
For relationship evaluation, detections are filtered at a confidence threshold of 0.1, and class-agnostic non-maximum suppression (NMS) is then applied with an IoU threshold of 0.7. At most 30 detections are retained per image. For detection mAP@0.5, the confidence threshold is 0.001, with the same NMS threshold and at most 200 detections per image.
Predicted objects are processed in descending confidence order and matched one-to-one to ground-truth objects of the same class. Each prediction is assigned to the unmatched eligible object with the highest IoU, requiring IoU strictly greater than 0.5. Relationships are then evaluated over valid off-diagonal directed object pairs, with each relationship independently predicted positive when its probability exceeds 0.5. Positive relationships involving unmatched predicted objects count as false positives.

\begin{table}[t]
\centering
\caption{Overall Performance Comparison with Literature}
\label{tab:baseline_overall}
\scriptsize
\renewcommand{\arraystretch}{1.12}
\resizebox{\linewidth}{!}{
\begin{tabular}{lcccccc}
\toprule
Method & mAP@0.5 (\%) & OP (\%) & OR (\%) & F1 (\%) & SceneAcc (\%) & GT/Pred (\%)\\
\midrule
VMRN~\cite{VMRN}
& 61.06 & \textbf{59.05} & 8.76 & 15.25 & 10.70 & 2.98/1.13\\
D3G~\cite{rabino2025modern}
& 77.50 & 26.91 & 20.05 & 22.98 & 10.97 & 2.98/1.16\\
EGTR~\cite{im2024egtr}
& 78.27 & 53.43 & 8.95 & 15.34 & 9.67 & 2.98/0.25\\
Our baseline method
& \textbf{90.00} & 21.87 & \textbf{33.20} & \textbf{26.37} & \textbf{12.52} & 2.98/3.12\\
\bottomrule
\end{tabular}
}
\vspace{-5mm}
\end{table}

\paragraph{Reproduction of Comparison Methods}
We reproduce three representative manipulation relationship detection methods: VMRN~\cite{VMRN}, D3G~\cite{rabino2025modern}, and EGTR~\cite{im2024egtr}. For D3G, we pretrain the object detector and then jointly train the detector and graph module, retaining the original binary cross-entropy loss for relationship prediction. The checkpoint with the highest validation score is used for evaluation. For EGTR, we adapt only its manipulation relationship detection branch because ManipRelaD focuses on MRG detection rather than the additional semantic prediction tasks addressed by EGTR.

\begin{figure}[t]
    \centering
    \includegraphics[width=0.96\linewidth]{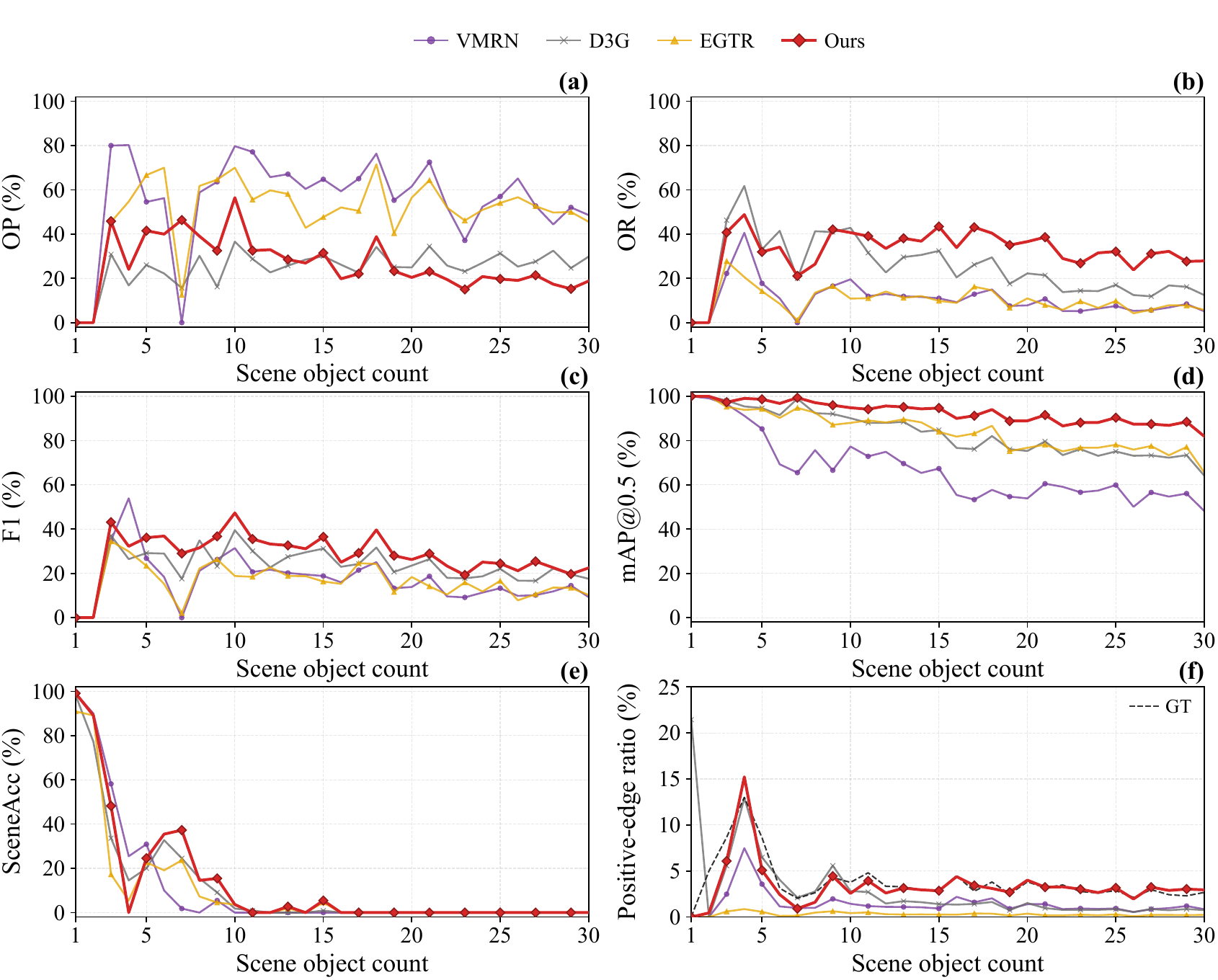}
    \vspace{-2mm}
    \caption{Per-object-count comparison across all evaluated methods: (a) object-pair precision (OP), (b) object-pair recall (OR), (c) F1 score, (d) detection mAP@0.5, (e) full-scene accuracy (SceneAcc), and (f) positive-edge ratio.}
    \label{fig:baseline_by_count}
    \vspace{-7mm}
\end{figure}

\paragraph{Overall Performance}
As shown in Table~\ref{tab:baseline_overall}, the ManipRelaD baseline method achieves the highest detection mAP@0.5, F1, and SceneAcc. Its F1 advantage over D3G is 3.39 percentage points, while detection mAP@0.5 and SceneAcc are 12.50 and 1.55 percentage points higher, respectively. The ManipRelaD baseline provides a better precision--recall balance in relationship detection, which is relevant to downstream removal planning: missed relationships can omit necessary precedence constraints, whereas spurious ones can unnecessarily restrict feasible removal choices.

\paragraph{Graph Sparsity and Metric Behavior}
Positive-edge ratios reveal distinct prediction patterns: VMRN, D3G, and EGTR have predicted positive-edge ratios of 1.13\%, 1.16\%, and 0.25\%, respectively. The ManipRelaD baseline has a positive-edge ratio of 3.12\%, close to the ground-truth ratio of 2.98\%. It also more closely tracks the variation in the ground-truth ratio across object counts in Fig.~\ref{fig:baseline_by_count}(f). Although density agreement alone does not establish correctness, the leading F1 further indicates that the method preserves graph sparsity while detecting valid relationships.

\paragraph{Object-Count Sensitivity}
For the one-object subset in Fig.~\ref{fig:baseline_by_count}, no ground-truth off-diagonal relationship exists, so OP, OR, and F1 are reported as 0\%, while detection mAP@0.5 is 100\% for all evaluated methods. The ManipRelaD baseline method outperforms all comparison methods in F1 in 26 of the 29 multi-object subsets and in detection mAP@0.5 in 27. This pattern indicates that the method maintains a better precision--recall balance and more accurate object detection across scene complexities. The advantage also persists in densely populated scenes. Averaged across the ten object-count subsets containing 21--30 objects, the ManipRelaD baseline achieves a detection mAP@0.5 of 87.69\% and an F1 of 23.22\%, compared with 73.37\% and 19.54\% for D3G, respectively. At 30 objects, its detection mAP@0.5 and F1 remain at 81.92\% and 22.46\%. However, SceneAcc is zero for all evaluated methods throughout the 21--30-object range. These results distinguish accurate object detection and individual relationship prediction from complete scene recovery, which requires every object and directed relationship to be correctly predicted.

\begin{table}[t]
\centering
\caption{Overall performance comparison using different detectors in Stage-1.}
\label{tab:stage1_detector}
\scriptsize
\renewcommand{\arraystretch}{1.12}
\resizebox{\linewidth}{!}{
\begin{tabular}{lccccc}
\toprule
Stage-1 Detector & mAP@0.5 (\%) & OP (\%) & OR (\%) & F1 (\%) & SceneAcc (\%)\\
\midrule
YOLO11
& 17.91 & 1.96 & 2.38 & 2.15 & 0.00 \\
ResNet-50 + Deformable DETR
& 78.26 & 11.18 & 25.98 & 15.64 & 9.61 \\
DFormerV2-S + Deformable DETR
& \textbf{90.00} & \textbf{21.87} & \textbf{33.20} & \textbf{26.37} & \textbf{12.52} \\
\bottomrule
\end{tabular}
}
\vspace{-7mm}
\end{table}

\subsubsection{Stage-1 Detector Comparison and Stage-2 Ablation Studies}
Stage-1 detectors are compared using their predicted bounding boxes, whereas Stage-2 components are ablated using object point clouds cropped according to ground-truth bounding boxes. All Stage-1 detector variants use the same PointNet++ based Stage-2 architecture and training procedure, while all Stage-2 ablation variants share the same settings except for the ablated components. The Stage-1 detector comparison follows the unified end-to-end evaluation protocol described above. Stage-2 ablations use ground-truth bounding boxes and object categories, with SceneAcc measuring exact recovery of the complete directed relationship graph.

\paragraph{Stage-1 Detector Comparison}
Table~\ref{tab:stage1_detector} compares the effect of three Stage-1
detector configurations on downstream MRG detection. Each Stage-1 detector is frozen, while Stage-2 is fine-tuned on object point clouds cropped using its predicted boxes. Both Deformable DETR-based configurations outperform YOLO11 in detection mAP@0.5, OP, OR, F1, and SceneAcc, indicating that these configurations provide more effective object-level inputs for downstream MRG detection. Among the two Deformable DETR configurations, the DFormerV2-S-based RGB-D configuration improves detection mAP@0.5, F1, and SceneAcc over the RGB-only ResNet-50 configuration by 11.74, 10.74, and 2.91 percentage points, respectively.

\begin{table}[htbp]
\centering
\vspace{-2mm}
\caption{Stage-2 component ablation studies with ground-truth bounding boxes and object categories.}
\label{tab:stage2_ablation}
\scriptsize
\renewcommand{\arraystretch}{1.12}
\resizebox{\linewidth}{!}{
\begin{tabular}{lcccc}
\toprule
Stage-2 Component & OP (\%) & OR (\%) & F1 (\%) & SceneAcc (\%)\\
\midrule
w/o semantic feature & \textbf{42.99} & 42.54 & 42.77 & \textbf{16.97} \\
w/o pairwise geometry & 36.90 & \textbf{49.44} & 42.26 & 15.27 \\
Focal Tversky loss only & 36.55 & 24.13 & 29.07 & 14.94 \\
w/o semantic feature and pairwise geometry & 37.58 & 46.14 & 41.42 & 16.18 \\
Complete Stage-2 configuration & 42.62 & 43.01 & \textbf{42.81} & 16.58 \\
\bottomrule
\end{tabular}
}
\vspace{-3mm}
\end{table}

\paragraph{Stage-2 Component Ablation}
Table~\ref{tab:stage2_ablation} shows that using Focal Tversky loss alone causes the largest degradation, including a 13.74-point decrease in F1. Both OP and OR decrease, with a larger reduction in OR than in OP, indicating that the additional Dice and auxiliary BCE terms jointly help recover sparse positive relationships while maintaining precision. Removing pairwise geometry lowers OP by 5.72 points while increasing OR by 6.43 points, resulting in a 0.55-point decrease in F1. This trade-off suggests that pairwise geometry helps maintain a better precision--recall balance. Removing the semantic feature leaves F1 nearly unchanged.
Jointly removing the semantic feature and pairwise geometry reduces F1 by 1.39 points to 41.42\%, exceeding the reduction caused by removing either feature individually. This pattern suggests that the two cues provide complementary information for MRG detection.

With ground-truth bounding boxes and object categories, the complete Stage-2 configuration achieves an F1 of 42.81\%, compared with 26.37\% for the complete two-stage pipeline.

\section{Conclusion}
This work establishes ManipRelaD as a contact-force-informed benchmark for MRG detection in dense tabletop clutter scenes.
The constructed multi-view ManipRelaD dataset contains 3,036 scenes with instance segmentation, 6D object poses, and contact-force-derived MRGs. 
By deriving each MRG edge from pairwise inter-object contact forces measured in a settled scene, the developed annotation procedure is able to avoid repeated object-removal simulations, prevent indirect motion propagated through support chains from being labeled as a direct relationship, 
and retain manipulation relationships involving direct load-bearing interactions that removal-based annotation may miss under redundant support.
Meanwhile, the proposed geometry-aware MRG detection baseline method detects MRG edges from RGB-D observations by reasoning over object-level point-cloud representations with semantic and positional context. Under the adopted evaluation protocol, it achieves a detection mAP@0.5 of 90.00\% and an F1 of 26.37\%, outperforming the evaluated methods on these two metrics. 

The current ManipRelaD dataset contains only simulated scenes generated from 142 object assets.
Future work will therefore focus on extending our benchmark to a broader range of objects and real-world scenarios by collecting real-world data, as well as further integrating MRG detection with grasp planning and iterative scene updates for physical manipulation tasks.

\bibliographystyle{IEEEtran}
\bibliography{ref}

\end{document}